\documentclass[conference]{IEEEtran}
\usepackage{times}

\usepackage[numbers]{natbib}
\usepackage{multicol}
\usepackage[bookmarks=true]{hyperref}

\usepackage{graphicx} 
\usepackage{amsmath}  
\usepackage{amssymb}  
\usepackage{bm}
\usepackage{caption}
\usepackage{booktabs}

\usepackage{acronym}
\acrodef{GBP}[GBP]{Gaussian Belief Propagation}
\acrodef{BP}[BP]{Belief Propagation}
\acrodef{LBP}[LBP]{Loopy Belief Propagation}
\acrodef{MAP}[MAP]{Maximum A Posteriori}
\acrodef{RMSE}[RMSE]{Root Mean Squared Error}
\acrodef{MSE}[MSE]{Mean Squared Error}
\acrodef{KL}[KL]{Kullback-Leibler}
\acrodef{PDF}[PDF]{Probability Density Function}
\acrodef{CDF}[CDF]{Cumulative Density Function}

\begin{document}

\title{
Quantised GBP: An Information Theoretic Approach to Compression in Multi-Robot Communication
}


\author{\authorblockN{Tom Yates, Yuzhou Cheng, Pedro A.M. Mediano, Andrew J. Davison}
\authorblockA{Imperial College London, 
email: t.yates25@imperial.ac.uk}}


\let\oldtwocolumn\twocolumn
\renewcommand\twocolumn[1][]{%
    \oldtwocolumn[{#1}{
        \begin{center}
            \includegraphics[width=0.95\textwidth]{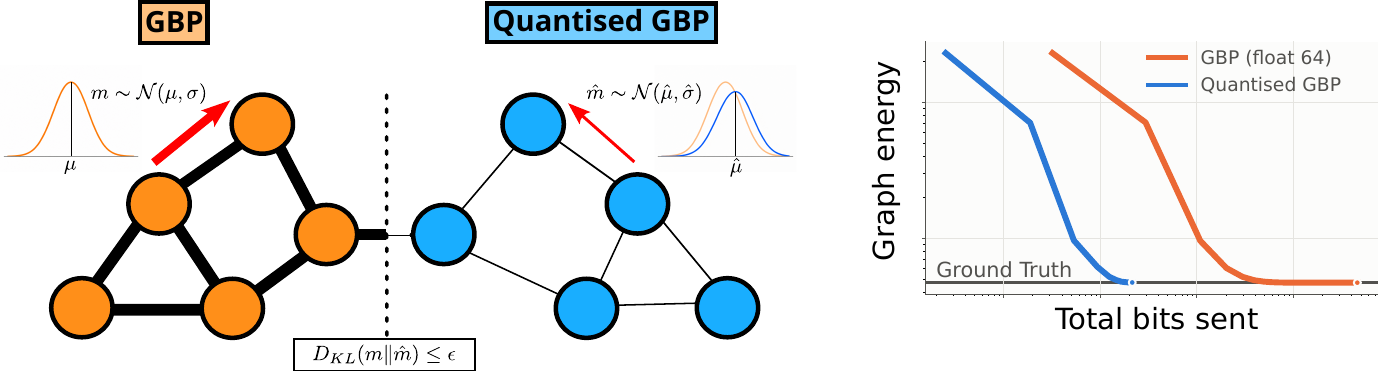}
            \captionof{figure}{\textbf{Quantised GBP converges to similar beliefs with significantly less communication.}
            Quantised messages target a $D_{KL}$ tolerance $\epsilon$ to GBP, causing comparable graph energy for fewer bits sent.}
            \label{fig:teaser}
        \end{center}
    }]
}

\maketitle


\begin{abstract}
\ac{GBP} is an increasingly popular distributed factor graph optimiser for robot SLAM systems that proceeds via message-passing, but high correlation between successive messages results in significant communication redundancy.
We propose an online quantisation scheme for \ac{GBP} exploiting predictive distributions, parameter whitening and bit allocation techniques while using only locally available information.
Each transmitted bit progressively refines a prediction of the message, enabling fine-grained control over quantisation error.
We evaluate our approach on synthetic multi-robot localisation problems and public 2-dimensional pose-graph optimisation datasets, achieving a 98\% reduction in transmitted bits relative to standard \ac{GBP} with minimal accuracy loss.
\end{abstract}

\IEEEpeerreviewmaketitle


\section{INTRODUCTION}
Multi-robot systems improve the localisation and mapping capabilities of single robots by combining observations from multiple agents.
Centralised approaches require observations to be transmitted to a shared server for optimisation, however this introduces a single point of failure and limits scalability.

\ac{GBP} offers a promising alternative framework for distributed optimisation, relying solely on local computation and message passing \citep{futuremapping2}.
This allows robots to collaboratively estimate their environment without a central server, while naturally accommodating changes to the underlying factor graph as robots join the network, leave or gather new observations.

However, inter-robot communication is subject to practical constraints, such as bandwidth-constrained networks, the energy cost of wireless communication, and vulnerability to interference or jamming.
These motivate reducing the communication overhead of \ac{GBP}.
Crucially, however, to remain distributed any quantisation scheme must be calculated online and use only locally available computation.

This leaves 3 properties we can use for compression:

\textbf{Property 1: Messages are Temporally Correlated.} 
After initialising, successive \ac{GBP} messages are strongly correlated, introducing substantial redundancy. 
This encourages quantising relative to predictions that are based on previous communication rather than transmitted in full.

\textbf{Property 2: Messages are Gaussian Distributions.}
Ideally, additional bits would be allocated according to the impact of each message on neighbouring beliefs, however this can't be determined with local information.
Instead, we can use the innovation between successive messages as a proxy for message impact, allocating fewer bits to messages that change little.
Given messages represent probability distributions, innovation is measured using \ac{KL} divergence, which is validated empirically in Section \ref{sec:experiments}.

\textbf{Property 3: Message Parameters Converge Separately.}
\ac{GBP} messages are comprised of a mean and a variance, each of which converge at different rates.
Communication of parameters that have already converged is therefore redundant.

In this paper, we present a quantised variant of \ac{GBP} that exploits these 3 properties.
Our contributions are:
\begin{enumerate}
    \item A fully-distributed, online quantisation scheme for \ac{GBP} combining predictive distributions, parameter whitening \& discrete bit allocation.
    \item An evaluation of our quantisation scheme across real-world pose graph optimisation datasets and synthetic multi-robot localisation problems.
    \item A derivation of the second-order approximation to Gaussian \ac{KL} divergence, establishing separability of all parameters' quantisation errors.
\end{enumerate}

\section{PRELIMINARIES}

\subsection{Factor Graphs}
\label{sec:factor_graphs}
Many problems in robotics can be decomposed into unknown variables that we would like to infer from sensor data.
These inference problems are often represented as factor graphs - bi-partite, bi-directional graphs made of variable nodes (our unknown variables) and factor nodes (constraints derived from sensor measurements).

We use $\mathbf{x}_j$ to represent the state of variable node $v_j$, and $\mathbf{x}$ for the global state of all graph variables.
Each factor $f_i$ depends on its neighbouring nodes $\mathbf{x}_{\mathcal N(i)}$, where $\mathcal N(i)$ denotes $f_i$'s neighbours.
The residual associated with factor $f_i$ is

$$
\mathbf{r}_i(\mathbf{x}_{\mathcal N(i)})
= \mathbf{d}_i-h_i(\mathbf{x}_{\mathcal N(i)})
$$

where $\mathbf{d}_i$ is the sensor's actual measurement and $h_i$ is the measurement function. 
Assuming independent measurement noise, the joint distribution over all variables factorises as

$$
p(\mathbf{x}) \propto \prod_i f_i(\mathbf{x}_{\mathcal N(i)})
$$

where each factor is defined by

$$
f_i(\mathbf{x}_{\mathcal N(i)}) \propto
\exp\left(-\frac12 
\boldsymbol{r}_i^\top
\boldsymbol{\Sigma}_i^{-1}
\boldsymbol{r}_i \right)
$$

If $h_i$ is a linear function, both $p(\mathbf{x})$ and $f_i$ are Gaussian.
For more information on factor graphs, see \citet{dellaert}.


\subsection{Gaussian Belief Propagation}
\label{sec:GBP}
\ac{GBP} is a distributed optimisation algorithm for marginal inference on factor graphs, iterating via local message passing.
All variable and factor nodes are assumed to be Gaussian.
We represent a Gaussian distribution in information form as:
\begin{equation*}
    \mathcal{N}(\bm{X};\bm{\mu}, \bm{\Sigma}) \to \mathcal{N}^{-1}(\bm{X};\bm{\eta}, \bm{\Lambda})
\end{equation*}
where $\bm{\Lambda}=\bm{\Sigma}^{-1}$ and $\bm{\eta}=\bm{\Lambda}\bm{\mu}$ are the precision matrix and information vector respectively.

One iteration of \ac{GBP} consists of steps outlined below. 
For further information on \ac{GBP}, see \citet{visual_intro}.
\begin{enumerate}
    \item Variable to Factor message: A message from a variable $v_j$ to a connected factor $f_i$ is the product of all incoming messages to $v_j$ except the message from $f_i$.
    \item Factor to Variable message: A message from factor $f_i$ to a connected variable $v_j$ is computed by marginalising the product of the factor's potential with all incoming messages to $f_i$ except the message from $v_j$.
    \item Variable Belief Update: A variable $v_j$ updates its belief by taking the product of all incoming messages from its connected neighbours.
\end{enumerate}

In standard \ac{GBP}, we assume the graph is Gaussian and therefore $h_i$ is linear. 
If $h_i$ is non-linear we simply take the first-order Taylor expansion around the current state estimate of the factor's neighbours $\mathbf{x}_{\mathcal{N}(i)}$ for a Gaussian approximation.
After linearisation, we continue with Section \ref{sec:GBP}'s \ac{GBP} operations as standard.
The measurement function $h_i$ is then re-linearised as the state estimate evolves.

\section{METHOD}
\label{sec:method}

\begin{figure*}
\centering
\includegraphics[width=0.97\textwidth]{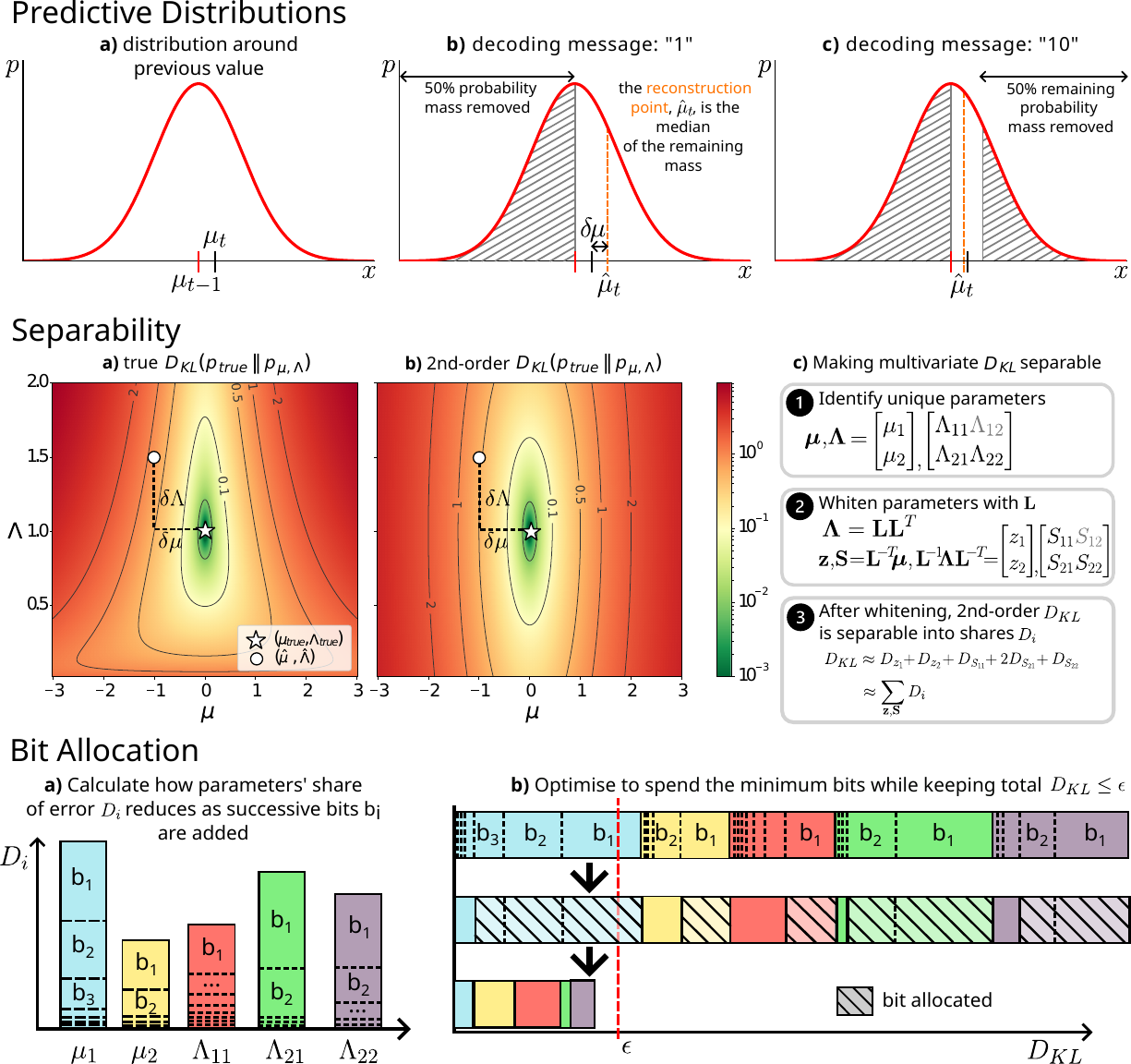}
\caption{
\textbf{Predictive Distributions:} 
(a) Each node maintains a predictive distribution for its next incoming message.
(b-c) Each successive bit halves the remaining probability mass, with the median of the resulting interval used as the reconstruction point.
High-probability values therefore require fewer bits than low-probability values.
We use a Cauchy predictive distribution (alternatives are explored in Appendix \ref{sec:app_predictions}).
\protect\\
\protect\\
\textbf{Separability:} (a-b) Geometry of the true and second-order $D_{KL}$ between Gaussian distributions. 
For small quantisation errors ($\delta\mu$ \& $\delta\Lambda$), the approximation is accurate and its axis-aligned contours demonstrate that the mean and precision error contribute independently to $D_{KL}$.
(c) In the multivariate case, whitening using $\mathbf{L}$ makes the 2nd-order $D_{KL}$ separable into contributions $D_i$ from individual parameters.
\protect\\
\protect\\
\textbf{Bit Allocation:}
(a) For each parameter, we calculate how its distortion contribution $D_i$ decreases as successive bits are allocated, up to a maximum ($B_{max}$).
(b) We then optimise for the minimum total number of bits to keep the sum of these contributions within the quantisation tolerance $\epsilon$.}
\label{fig:method}
\end{figure*}

Our algorithm is entirely distributed and can run online, retaining the properties that make \ac{GBP} an attractive optimiser.
On scope, we focus on quantising \ac{GBP} message parameters, rather than their final composition into a transmitted bitstream. 
We therefore assume reliable communication and do not consider signalling overhead, transmission protocols or error correction.

Additionally, we make three assumptions, validated empirically in Section \ref{sec:experiments}:
\begin{enumerate}
    \item \textbf{Message error reflects belief error.} 
    $D_{KL}$ can then measure message quantisation error as a local proxy for converged variable belief error.
    \item \textbf{Message quantisation error is small.} 
    The second-order approximation of message $D_{KL}$ can then measure quantisation error.
    \item \textbf{Successive message precisions remain similar.} 
    We can therefore assume $\hat{\bm{\Lambda}}_{t-1}\approx\bm{\Lambda}_t$, and so $\hat{\bm{L}}_{t-1} \approx \bm{L}_t$, where $\bm{\Lambda}=\bm{L}\bm{L}^{T}$.
\end{enumerate}
None of these assumptions are a prerequisite for the algorithm to operate. 
Instead, they justify approximations that improve computational and communication efficiency.
When these assumptions are violated, we expected reduced communication savings for a given level of converged belief accuracy.

We first describe our quantisation scheme for the simplest case where all variable beliefs are scalar and all measurement models $h_i$ between variables are linear.
We then extend our approach to encompass non-linear, non-euclidean \& higher-dimensional graphs.
They key elements of our quantisation scheme are shown in Figure \ref{fig:method}.


\subsection{Predictive Distributions}
\label{sec:scalar_encoding_scheme}
We begin by considering the messages being sent from a sending node ("sender") to a receiving node ("receiver").
In the scalar case, each message represents a Gaussian distribution defined with mean $\mu$ and precision $\Lambda$.
We could send these values directly with low-precision floats, but the number of bits would then be constant.
Instead, we apply bits dynamically using predictive distributions centred around historic communication.
Smaller message changes result in fewer bits sent.
Further detail is contained below - note that we only consider $\mu$, though we apply the same process to $\Lambda$.

Successive \ac{GBP} messages are highly correlated.
Each node therefore predicts the next value ($\hat{\mu}_t$) received from each neighbour at time $t$ based on its historic messages.
For our quantisation scheme the received value will have some quantisation error, so we use $\hat{\mu}_t$ not $\mu_t$.
For its prediction, each node uses a Cauchy distribution with centre $\hat{\mu}_{t-1}$ and scale parameter $|\hat{\mu}_{t-1}-\hat{\mu}_{t-2}|$ (floored at a small value).

On receipt, the receiver then reads $\hat{\mu}_t$ as a sequential series of bits, with each bit dividing the remaining probability mass of the Cauchy prediction in half (0 indicates $\mu_t$ is in the distribution's lower half, 1 indicates the upper half).
Once the node has decoded all bits from $\hat{\mu}_t$'s message, it will be left with a truncated distribution of possible values.
It takes $\hat{\mu_t}$ as the median of these values. 
This approach is motivated by \citet{shannon}'s source coding theorem: by dividing the probability mass equally, each bit conveys one bit of information under the predictive distribution.
See Predictive Distributions in Figure \ref{fig:method} for a visualisation of this process.

For a receiver to decode such a message, the sender must encode it.
We assume local knowledge, so the sender can only use messages it previously sent to the receiver for computation. 
With this, however, it can reconstruct the receiver's predictive distribution, $\text{Cauchy}(\hat{\mu}_{t-1}, |\hat{\mu}_{t-1}-\hat{\mu}_{t-2}|)$, and calculate how any sent message would be decoded.

In practice, the sender calculates its unquantised value $\mu_{t}$ and compares to the receiver's initial prediction $\hat{\mu}_{t-1}$. 
The sender then incrementally adds bits to the message, refining $\hat{\mu}_t$ until $D_{\mathrm{KL}}(m\|\hat{m})$ (\ac{KL} divergence between the unquantised and quantised messages, $m$ \& $\hat{m}$) is below a shared, pre-defined error tolerance $\epsilon$ or its bit budget is exceeded.

Under this scheme, any predictive distribution with infinite support will return the correct values with enough allocated bits.
However predictions more accurate to the true distribution of $\hat{\mu}$ values will produce messages with fewer bits.
Cauchy was selected for its heavy tails and optimised libraries, and alternative distributions are analysed in Appendix \ref{sec:app_predictions}.

While the same steps are applied to $\Lambda$, quantisation error can make $\hat{\Lambda}$ be reconstructed negative, causing an ill-posed graph and \ac{GBP} to diverge.
To guarantee positivity, we instead predict, encode and send values of
\begin{equation}
    H = \log \Lambda
\end{equation}

On initialisation, all nodes use a synthetic previous message $m_0 = (\mu_0, \Lambda_0)$ and residual, chosen to represent high uncertainty.
While this gives poor predictions on the first iteration, this simply causes additional bits to encode the message.
Subsequent messages then update these predictions.

\subsection{Bit Allocation}
\label{sec:scalar_dynamic_allocation}


In each message we are quantising 2 parameters, $\mu$ and $\Lambda$, whose quantisation errors are $\delta\mu=\hat{\mu} - \mu$ and $\delta\Lambda=\hat{\Lambda}-\Lambda$.
$D_{KL}$ is a function of both, so it's not clear how $\delta\mu$ or $\delta\Lambda$ affect it.
A node could add all bits to $\mu$ or $\Lambda$, each of which would likely reduce $D_{KL}$ but may never get it below tolerance $\epsilon$. 
Instead, we want to allocate bits between $\mu$ and $\Lambda$ to minimise the total number of bits for $D_{KL}\le \epsilon$.

A greedy approach would allocate each bit to whichever parameter reduces $D_{\mathrm{KL}}$ the most. 
However $D_{\mathrm{KL}}$ doesn't decrease monotonically with bits, so messages quickly get stuck in local minima.
Alternatively, evaluating $D_{\mathrm{KL}}$ for all possible allocations is computationally prohibitive.

The issue is the error cross term $\delta\Lambda\delta\mu^2$ in the \ac{KL} Divergence between a scalar Gaussian and its quantised distribution (derived in Appendix \ref{app:scalar_fisher}):
\begin{equation}
    D_{\mathrm{KL}}(m\|\hat{m}) = \frac{1}{2} ( -\log{(1+\frac{\delta\Lambda}{\Lambda})} + \frac{\delta\Lambda}{\Lambda} + (\Lambda+\delta\Lambda)\delta\mu^2)
\end{equation} 
$\delta\Lambda$'s contribution to $D_{\mathrm{KL}}$ depends on the current $\delta\mu$ and vice-versa, making bit allocation a joint optimisation problem.

If instead we use the 2nd order expansion of the \ac{KL} divergence
\begin{align}
\label{eqn:scalar_kl}
    D_{\mathrm{KL}}(m\|\hat{m}) &\approx \frac{1}{2} \Lambda (\delta \mu)^2 + \frac{1}{4\Lambda^2}(\delta\Lambda)^2 \\
    & = \frac12
    \begin{bmatrix}\delta\mu & \delta\Lambda\end{bmatrix}
    \underbrace{\begin{bmatrix}
    \Lambda & 0\\
    0 & \frac{1}{2\Lambda^2}
    \end{bmatrix}}_{\text{Fisher information matrix}}
    \begin{bmatrix}\delta\mu\\\delta\Lambda\end{bmatrix}.
\end{align}
we remove all cross-terms and it becomes separable (can be expressed as the sum of contributions from individual scalar parameters, proof in Appendix \ref{app:scalar_fisher}).
In vector form, the resulting diagonal transform is equivalent to the Fisher Information matrix.
Accordingly, separability is the reason we define messages with $\mu$ and $\Lambda$, rather than the more common $\eta$ and $\Lambda$.
Separability in Figure \ref{fig:method} visualises how this approximation affects the error.

$D_{\mathrm{KL}}$'s separability lets us calculate each parameter's $D_{KL}$ contribution ("distortion") independently for any number of allocated bits.
For each parameter, we calculate its distortion for allocations of up to $B_{max}$ bits, storing the running minimum $D_{KL}$ achievable with each bit budget.
We then search these values for the allocation that minimises the total number of bits while keeping the message's $D_{KL}$ within $\epsilon$.
A multivariate example of this is shown in Separability of Figure \ref{fig:method}.


\subsection{Multidimensional Graphs}
\label{sec:encoding_vectors}

The natural extension to vector-valued messages would treat each $\bm{\mu}$ and $\bm{\Lambda}$ element as a scalar parameter to be quantised independently.
However correlations between $\bm{\mu}$ co-ordinates introduce $D_{KL}$ cross-terms.
We therefore first decorrelate ("whiten") the message parameters to remove them.

We start by Cholesky decomposing the positive definite matrix $\bm{\Lambda}=\bm{L}\bm{L}^T$ for its Cholesky Factor $\bm{L}$.
Consider the transform $\bm{y}=\bm{L}^T(\bm{x}-\bm{\mu})$. 
Then $\operatorname{Cov}(\bm{y})=\bm{L}^T\bm{\Sigma}\bm{L}=\bm{L}^T(\bm{L}^{-T}\bm{L}^{-1})\bm{L}=\bm{I}$, so this transform decorrelates the state co-ordinates with unit variance.
We can then understand pre-multiplication by $\bm{L}^T$ as mapping $\bm{\mu}$ and $\bm{\Lambda}$ to a whitened co-ordinate frame.
We therefore transform the message mean and precision into this co-ordinate system:
\begin{align}
    \label{eqn:z_space}
    \bm{z} &= \bm{L}^{T} \bm{\mu} \\
    \bm{S} &= \bm{L}^{-1} \bm{\Lambda} \bm{L}^{-T}
\end{align}

In these co-ordinates, the second-order approximation of $D_{KL}$ becomes separable (proven in Appendix \ref{app:vector-fisher}):
\begin{align}
    D_{\mathrm{KL}} &\approx \frac{1}{2}\delta\bm{\mu}^T\bm{L}\bm{L}^T\delta\bm{\mu}
    + \frac{1}{4}\| \bm{L}^{-1} \delta\bm{\Lambda} \bm{L}^{-T} \|^2_F \\
    &= \frac{1}{2}\delta\bm{z}^T\delta\bm{z} + \frac{1}{4}\|\delta\bm{S}\|^2_F \\
    &= \frac{1}{2}\sum_{i=1}^m\delta z_{i}^2 + \frac{1}{4}\sum_{i=1}^m\sum_{j=1}^m |\delta S_{ij}|^2
\end{align}

Where we define $\delta\bm{z}=\bm{L}^T\delta\bm{\mu}$, $\delta\bm{S}=\bm{L}^{-1}\delta\bm{\Lambda}\bm{L}^{-T}$ and $\delta z_i$ and $\delta S_{ij}$ are the $i$-th and $ij$-th elements of $\delta\bm{z}$ and $\delta\bm{S}$.

If $\bm{z}$ \& $\bm{S}$ were transmitted directly, the receiver could reverse these transforms to reconstruct $\hat{\bm{\mu}}$ \& $\hat{\bm{\Lambda}}$.
Unfortunately, quantisation errors in $\hat{\bm{S}}$ can cause $\hat{\bm{\Lambda}}$ to be reconstructed non-positive definite, and risk \ac{GBP} diverging. 
To avoid this, we quantise the matrix logarithm of $\bm{S}$:
\begin{equation}
    \label{eqn:H_space}
    \bm{H}=\log{\bm{S}} = \log(\bm{L}^{-1}\bm{\Lambda}\bm{L}^{-T})
\end{equation}
From which the receiver reconstructs $\hat{\bm{S}}=\exp(\hat{\bm{H}})$, which is guarantee to be positive definite because $\bm{H}$ is symmetric.
Given its symmetry, only its lower triangular values need to be transmitted.

While the sender could whiten its message co-ordinates each iteration with $\bm{L}_t$, the receiver could not recover $\hat{\bm{\mu}}_t$ without already knowing $\bm{L}_t$.
The same issue occurs recovering $\hat{\bm{\Lambda}}_t$ from $\hat{\bm{H}}_t$.
For reconstruction the receiver therefore must use the previous message's decoded Cholesky factor $\hat{\bm{L}}_{t-1}$, which is available to both nodes.
In doing so, we assume successive messages are correlated enough for assumption 2 to hold ($\hat{\bm{L}}_{t-1}\approx{\bm{L}}_t$).

For consistent encoding \& decoding, the sender must also use $\hat{\bm{L}}_{t-1}$ when transforming $(\bm{\mu}, \bm{\Lambda})$ to $(\bm{z}, \bm{H})$.

If $\hat{\bm{L}}_{t-1}$ differs substantially from $\bm{L}_t$, the transform does not fully whiten the message, leaving correlations between co-ordinates.
As a result, our assumed separability of $D_{\mathrm{KL}}$ becomes less accurate, causing less optimal bit allocation.
This is most common during early iterations, when message precisions change rapidly.
However, empirically we show that this has little effect on message bit lengths (Section \ref{sec:experiments}).

Section \ref{sec:scalar_dynamic_allocation}'s scalar bit allocation scheme extends directly to vector messages by treating each element of $\bm{z}$ and each unique element of $\bm{H}$ as an independent parameter.
With the separable approximation of $D_{\mathrm{KL}}$, we calculate each parameter's distortion for successive bit allocations.
Next we search for the allocation minimising the total number of bits while keeping $D_{\mathrm{KL}}\le\epsilon$, as illustrated in Bit Allocation of Figure \ref{fig:method}.


\subsection{Non-Linear Measurements}
\label{sec:encoding_nonlinear_measurements}
Although we have thus far assumed linear measurement functions $h_i$, robotic sensors commonly involve non-linear measurements, such as relative range or bearing.
Our algorithm extends naturally to non-linear \ac{GBP}, as quantisation is applied to the Gaussian messages produced after linearisation.
Messages are encoded and decoded as described above, without modifying the standard message computation or linearisation procedure.

However, quantisation error can affect state estimates and their subsequent linearisation points.
In our implementation, non-linear factors are re-linearised at every iteration using the latest state estimates.
The effect of quantisation on non-linear measurements, and thus non-Gaussian graphs, is explored empirically in Section \ref{sec:experiments}.

\subsection{Lie Groups}
\label{sec:encoding_lie_groups}

Lastly, we extend our quantisation scheme to Lie groups, such as $SE(2)$ \& $SE(3)$. 
In Lie group \ac{GBP}, Gaussian messages are represented by a mean transform $X_t$ on the manifold and a precision matrix $\bm{\Lambda}_t$ in its tangent space, as described by \citet{robot_web} \& \citet{dancers}. 

In our quantisation we instead represent messages in the tangent space at the previous decoded mean $\hat{X}_{t-1}$, as it is known by both sender and receiver.
The mean is therefore the residual from $\hat{X}_{t-1}$, expressed as a vector $\bm{\tau}_t$ in its tangent space using
\begin{equation*}
    \bm{\tau}_t = \operatorname{Log}(\hat{X}_{t-1}^{-1}X_t) = X_t \ominus \hat{X}_{t-1}
\end{equation*}

This residual is then whitened using $\hat{\bm{L}}_{t-1}$, as in Section \ref{sec:encoding_vectors}.
\begin{equation*}
    \bm{z}_t = \hat{\bm{L}}_{t-1}^T \bm{\tau}_t
\end{equation*}
Since the residual is zero when the mean is unchanged, the predictive distribution for $\hat{\bm{z}}_t$ is centred at the origin.

Similarly, the precision $\bm{\Lambda}_t$, originally expressed in the tangent space at $X_t$, is transported to the tangent space at $\hat{X}_{t-1}$ using the appropriate Lie group Jacobian.
With both parameters expressed in this common co-ordinate system, we apply the whitening and log-precision transformations of Equations \ref{eqn:z_space} \& \ref{eqn:H_space}, and quantise the message as described previously.
The receiver then reverses these transformations, recovering the decoded mean on the manifold and its associated precision.

\section{EXPERIMENTAL RESULTS}
\label{sec:experiments}

\begin{figure*}[t]
\centering
\includegraphics[width=0.9\textwidth]{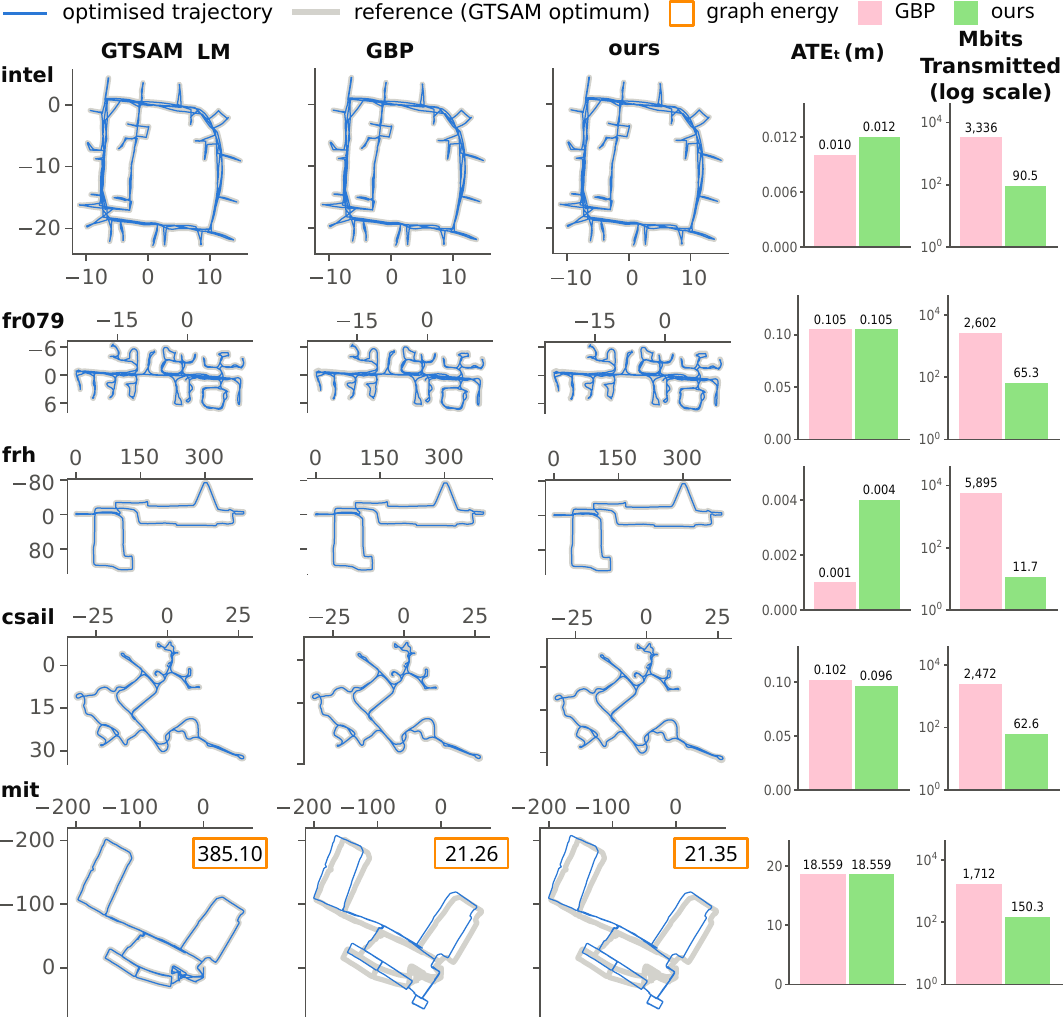}
\caption{\textbf{Quantised \ac{GBP} achieves comparable trajectory accuracy to standard \ac{GBP} while transmitting a fraction of the bits.} 
The first three columns show the optimised trajectories for 5 standard 2D pose-graph datasets.
GTSAM's Levenberg-Marquardt solution is used as the reference trajectory in the absence of ground truth.
Although quantisation increases $ATE_t$ on frh, the error is of the order of millimetres.
We include final graph energy in orange for mit, as both \ac{GBP} variants achieve lower graph energy than GTSAM (suggesting it converged to a poor local optimum), leading to large $ATE_t$s.}
\label{fig:pose_graphs}
\end{figure*}

We proceed first with our quantisation scheme's performance on standard 2D pose graph datasets, before measuring ablations on a synthetic multi-robot localisation problem, giving a 98\% reduction in bits transmitted compared to standard \ac{GBP} for minimal accuracy loss.
We then measure the impact of Section \ref{sec:method}'s 3 approximations.
All parameter values and computational specifications are detailed in Appendix \ref{sec:app_params}.

Performance is assessed on several 2-dimensional pose-graph datasets: intel, fr079, frh, csail \& mit \citep{pgo_datasets}.
In the absence of ground truth trajectories, we use solutions obtained from GTSAM's Levenberg-Marquardt optimiser \citep{gtsam} as a reference.
Results are shown in Figure \ref{fig:pose_graphs}.

Across all datasets, our method achieves comparable $ATE_t$ to unquantised \ac{GBP} while transmitting only 2-3\% as many bits.
Quantisation slightly increases the final factor graph energy for intel and csail, but has a negligible impact on trajectory error.
On MIT, both methods exhibit large $ATE_t$ relative to GTSAM, despite achieving lower graph energy. 
This suggests GTSAM converged to a poor local optimum, rather than either \ac{GBP} method failing to optimise the trajectory.
Overall, these results demonstrate substantial communication savings with minimal degradation in accuracy across a range of pose-graph problems.

Table \ref{tab:ablations} then shows our ablations, measured in a synthetic setting of 16 robots moving in concentric circles localising via each other \& 3 landmarks, as in \citet{robot_web}. 
Trajectories are included in Figure \ref{fig:multi_robot_trajectories} in the appendix.

\begin{table*}[t]
\centering
\caption{\textbf{Our method achieves comparable accuracy to full-precision \ac{GBP} while transmitting only 2\% as many bits.} 
Results show mean $\pm$ std over 5 seeds for 16 robots moving in concentric circles, localising from one another \& 3 landmarks. 
Whitening substantially improves communication efficiency \& trajectory accuracy, while optimised bit allocation further reduces communication by 58\%.
Encoding takes approximately 8$\times$ longer, with comparable decoding time.
\protect\\
\protect\\
\textbf{Baselines:} 
'Event-driven' prevents messages sending when $D_{KL}(m_t \| m_{t-1})$ is below a threshold.
'Uniform' quantisation scales messages by their largest parameter value before quantising them uniformly.
'Round-robin' allocates bits sequentially across parameters until $D_{KL}\le\epsilon$.}
\label{tab:ablations}
\begin{tabular}{lrrrr}
\toprule
Method & Total bits (Mbit) & ATE$_t$ (m) & Encode ($\mu$s) & Decode ($\mu$s) \\
\midrule
ours (whitened, allocated) & $2.96 \pm 0.03$ & $3.51 \pm 0.22$ & $1{,}072 \pm 37$ & $213 \pm 6$ \\
ours (whitened, round-robin) & $7.12 \pm 0.24$ & $3.83 \pm 0.27$ & $698 \pm 57$ & $197 \pm 13$ \\
ours (unwhitened, round-robin) & $16.71 \pm 0.46$ & $46.00 \pm 52.46$ & $690 \pm 60$ & $160 \pm 12$ \\
uniform quantiser (16-bit) & $47.05 \pm 0.60$ & $9.61 \pm 5.11$ & $176 \pm 22$ & $116 \pm 14$ \\
float16 (event-driven) & $30.02 \pm 0.26$ & $3.80 \pm 0.27$ & $161 \pm 22$ & $195 \pm 26$ \\
float32 (event-driven) & $58.79 \pm 0.30$ & $3.88 \pm 0.29$ & $140 \pm 12$ & $169 \pm 14$ \\
float64 (event-driven) & $118.54 \pm 1.51$ & $3.99 \pm 0.34$ & $139 \pm 11$ & $169 \pm 13$ \\
float64 (always send) & $143.48 \pm 0.00$ & $4.06 \pm 0.32$ & $134 \pm 6$ & $168 \pm 6$ \\
\bottomrule
\end{tabular}
\end{table*}

Our quantisation requires only 2\% of the transmitted bits to float64 \ac{GBP} for a comparable $ATE_t$. 
In contrast, event-driven messaging alone reduced communication by only 17\%, while lower floating-point precision yielded roughly proportional savings. 
Whitening proved particularly important, substantially reducing both communication and $ATE_t$ relative to the unwhitened variant.
Optimising bit allocation then further reduced communication by 58\%.

Despite the time required to decode messages being comparable, ours required 8x more encoding time than regular \ac{GBP}.
This was driven by calling an inverse \ac{CDF} function (described in Appendix \ref{sec:app_predictions}) to calculate the quantised value for each additional bit.
Alternative methods are considered in Appendix \ref{sec:app_allocation}, but offer similar encoding times.
Note that regular \ac{GBP} has non-zero encode/decode time as Lie group mappings are included.

This work focuses on quantising message parameters, so reported communication costs exclude the overhead of specifying variable bit lengths.
In practice, by moving from fixed to variable bit lengths, the receiver must know which bits are associated with which parameter for decoding.
A prefix with a unary encoding of these lengths would approximately double the transmitted bits, reducing the observed communication saving from 98\% to 96\%.
More efficient methods, such as Golomb-Rice coding, could reduce this overhead, but are outside this work's scope.
Additional overhead spent improving error-correction or robustness to dropped messages would further reduce the savings.

\begin{figure*}[t]
\centering
\includegraphics[width=0.9\textwidth]{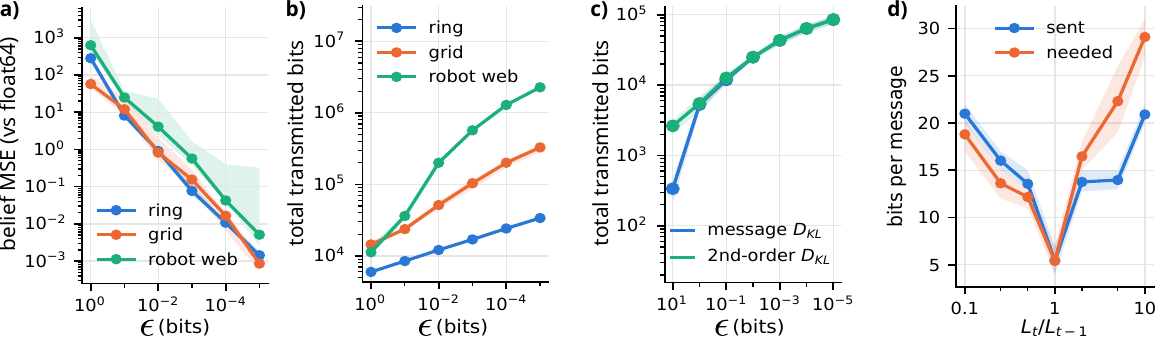}
\caption{\textbf{The impact of our approximations.}
(a-b) Across three synthetic graph topologies, reducing message $D_{KL}$ tolerance $\epsilon$ decreases converged belief \ac{MSE} but increases total transmitted bits.
Combined, this confirms message $D_{KL}$ is a good local proxy for belief error, allowing $\epsilon$ to control the trade-off between communication and accuracy.
(c) For small $\epsilon$, the second-order approximation of $D_{KL}$ results in near-identical communication to the true $D_{KL}$, supporting its use as our distortion metric.
(d) Using the previous message's Cholesky factor $L_{t-1}$ to whiten the current message can underestimate the required bits when $L_t > L_{t-1}$ and overestimate them when $L_t < L_{t-1}$.
Results are averaged over 200 synthetic pairs of consecutive 2D Gaussian messages varying the ratio $r$ in $L_t = rL_{t-1}$.}
\label{fig:assumptions_test}
\end{figure*}

Next we evaluate Section \ref{sec:method}'s approximations, with results shown in Figure \ref{fig:assumptions_test}.
Figure \ref{fig:assumptions_test}a indicates that reducing the message quantisation tolerance $\epsilon$ consistently reduces converged variable belief \ac{MSE} across a range of factor graph topologies.
Figure \ref{fig:assumptions_test}b highlights that this requires increased communication.
Together, these results demonstrate message $D_{KL}$ as a useful proxy for converged belief error, allowing $\epsilon$ to locally control the trade-off between accuracy and communication. 

Figure \ref{fig:assumptions_test}c shows that replacing $D_{KL}$ with its second-order approximation has negligible impact on communication costs for small $\epsilon$.
For large tolerances ($\epsilon \ge 10 $ bits), the curves diverge as the approximation becomes less accurate, consistent with the heatmaps in Separability (a-b) in Figure \ref{fig:method}.
Given most applications will want quantised messages to be close to the true values, we expect to operate in the regime with low quantisation error, where the second-order $D_{KL}$ is an appropriate error metric.

Figure \ref{fig:assumptions_test}d evaluates the assumption $L_{t-1}\approx L_t$. 
When message precision increases, using the previous Cholesky factor can underestimate quantisation error, causing too few bits to be allocated. 

We compare the true and approximated $D_{KL}$ in a static $10\times10$ 2D grid and a dynamic graph of four robots localising using each other and one landmark. 
At $\epsilon=0.01$ bits, the true tolerance is exceeded by 4.2\% and 26.2\% of messages, respectively. 
Consequently, the approximation transmits 11\% and 20\% fewer bits than required to satisfy the true tolerance. 
We attribute the larger discrepancy in dynamic graphs to shorter edge lifespans, during which messages can change significantly before stabilising.

We include additional experimental results in the Appendices, such as the impact of using different predictive distributions (Appendix \ref{sec:app_predictions}), alternative bit allocation techniques (Appendix \ref{sec:app_allocation}) and our methods' robustness to multi-robot localisation datasets (Appendix \ref{sec:app_mrclam}).

\section{RELATED LITERATURE}

\ac{GBP} has seen an extraordinary increase in popularity for robotics in the past few years.
Its widespread use comes from \ac{GBP}'s distributed nature \citep{futuremapping2}, as well as a surprising generality for non-Gaussian graphs despite its all-Gaussian assumption \citep{me}.
This has led to many promising applications in Continuous-Time SLAM \citep{breaking_time, hyperion}, Lidar Odometry \& Mapping \citep{gbp_loam} and novel hardware for computer vision \citep{BA_graphcore, pixvod}.
Arguably \ac{GBP}'s most natural applications are in multi-robot systems for localisation \citep{robot_web}, planning \citep{gbp_planning} and consensus \citep{dancers}.

Reducing message sizes is valuable both for distributed robotics and hardware implementations of \ac{GBP}.
In multi-robot systems, wireless communication is often energy-intensive, bandwidth-constrained and vulnerable to interference or jamming. 
On neurmorphic hardware, smaller messages can reduce data movement and memory requirements, potentially improving both energy efficiency and computational throughput.

Accordingly, quantisation of \ac{BP} messages has been investigated before.
For general, non-Gaussian \ac{BP}, \citet{quantised_non_gaussian_bp} approximates messages by truncating a weighted sum of orthonormal basis functions. 
In contrast, Gaussian messages are fully defined by a mean vector and covariance matrix, which can be quantised directly.

Previous efforts to quantise Gaussian messages generally rely on knowledge of the global graph.
\citet{kreidl_willsky} investigate communication-constrained \ac{BP}, but require expensive offline computation, a small, fixed number of iterations and a static graph.
\citet{fang_li} propose an adaptive, bitwise quantisation scheme, but restrict it to scalar Gaussian graphs and assume knowledge of neighbouring nodes' precisions.

Our aim is to instead quantise multivariate \ac{GBP} messages using entirely local information, keeping it distributed.
\citet{ihler} analysed the evolution of message errors through loopy \ac{BP}, showing convergence requires knowledge of graph topology and factor strengths so can't be guaranteed with local information.
They also show that \ac{KL} divergence of message error is a useful empirical indicator for global belief error.

Motivated by these findings, we use \ac{KL} divergence to control the quantisation error in individual Gaussian messages without requiring knowledge of the wider graph.
We evaluate the resulting trade-off between bits sent and converged belief accuracy experimentally.

\section{CONCLUSION}
\label{sec:conclusion}

We have proposed a new algorithm for quantising \ac{GBP} messages, achieving comparable trajectory accuracy to full-precision \ac{GBP} with substantially less communication. 
In a synthetic multi-robot localisation experiment, it transmits only 2\% as many bits, albeit with roughly 8× greater encoding time.

There are several nice properties to this algorithm. 
Firstly, if a user wants to reduce the error in converged means, a node can simply add more bits to the message in order to achieve more accurate values, giving us strong control over the trade-off between bit-consumption and accuracy (commonly known as rate-distortion).
Secondly, all computation is local, as all nodes only need to be aware of the messages they've sent and received along each edge, making it entirely suitable for distributed multi-robot communication settings.
Thirdly, bits are dynamically allocated between message parameters, such that parameters that have already converged receive $0$ bits.
As a result of that, messages become naturally event-driven - when a receiving node's prediction is already within $\epsilon$ of the true message, the sending node will not add any further bits.


These communication savings come with several limitations.
Table \ref{tab:ablations} highlights that quantising messages in our algorithm is approximately $8\times$ slower than standard float64 \ac{GBP}, and maintaining predictive distributions requires each node to store the 2 most recent decoded messages.
Furthermore, our approximation $L_{t-1} \approx L_{t}$ can underestimate quantisation error when message precisions change rapidly.

Opportunities for future work include a focus on practical deployment, and further improvements to compression.
First, real-robot experiments would establish performance under empirical hardware constraints.
Second, investigating improvements to unary prefixes, such as Golomb-Rice,  to specify how receivers identify the number of bits allocated to each parameter would give a more complete account of communication cost.
Third, incorporating the precision of neighbouring factors during quantisation should improve bit allocation, as \citet{ihler} demonstrates that message errors are more impactful between strongly coupled variables.
Fourth, more sophisticated predictive distributions could exploit Gaussian processes or conjugate priors to update with each sample while using minimal computation.

\section*{Acknowledgments}
We are grateful to many researchers with whom we have discussed some of the ideas in this paper, especially from the Robot Vision Group at Imperial.
This work was supported by ARIA.

\bibliographystyle{plainnat}
\bibliography{Arxiv_2027/references}

\onecolumn
\newpage
\section*{APPENDIX}

\subsection{Proof that the KL Divergence Between a Scalar Gaussian and its Quantised Distribution Is Separable to Second Order}
\label{app:scalar_fisher}

The KL Divergence between two scalar Gaussian distributions $p(x) =\mathcal{N(\mu_1, \sigma_1)}$, $q(x) = \mathcal{N(\mu_2, \sigma_2)}$ is given by:
\[
    D_{\mathrm{KL}}(p \| q) = \frac{1}{2} (\log{\frac{\sigma_2^2}{\sigma_1^2}}+\frac{\sigma_1^2 + (\mu_1 - \mu_2)^2}{\sigma_2^2} - 1)
\]

Let $p(x) = \mathcal{N}(\mu, \Lambda^{-1})=\mathcal{N}(\mu, \sigma^2)$ and $q(x)$ be its quantised counterpart $\hat{p}(x) = \mathcal{N}(\hat{\mu}, \hat{\Lambda}^{-1})= \mathcal{N}(\hat{\mu}, \hat{\sigma}^2)$.
We then have 
\begin{align*}
    D_{\mathrm{KL}}(p\|\hat{p}) &= \frac{1}{2} ( \log{\frac{\hat{\sigma}^2}{\sigma^2}} + \frac{\sigma^2 + (\mu - \hat{\mu}^2)}{\hat{\sigma}^2} - 1) \\
                       & = \frac{1}{2} ( \log{\frac{\Lambda}{\hat{\Lambda}}} + \frac{\hat{\Lambda}}{\Lambda} + \hat{\Lambda}(\mu - \hat{\mu}^2) - 1)
\end{align*}

If we then set
\[
    \hat{\mu} = \mu + \delta \mu, \quad \hat{\Lambda} = \Lambda + \delta\Lambda
\]
We get
\begin{align*}
    D_{\mathrm{KL}}(p\|\hat{p}) = \frac{1}{2} ( -\log{(1+\frac{\delta\Lambda}{\Lambda})} + 1 + \frac{\delta\Lambda}{\Lambda} + (\Lambda+\delta\Lambda)\delta\mu^2\ - 1)
\end{align*}

We use the following identity
\begin{align*}
    -\log(1+\epsilon) &= -\epsilon + \frac{1}{2}\epsilon^2 + O(\epsilon^3) \\
    -\log(1+\frac{\delta\Lambda}{\Lambda}) &= -\frac{\delta\Lambda}{\Lambda} + \frac{(\delta\Lambda)^2}{2\Lambda^2} + O(\delta\Lambda^3)
\end{align*}

To get
\begin{align*}
    D_{\mathrm{KL}}(p\|\hat{p}) &= \frac{1}{2}(-\frac{\delta\Lambda}{\Lambda} + \frac{(\delta\Lambda)^2}{2\Lambda^2} + O(\delta\Lambda^3) \\
    &\quad+ \frac{\delta\Lambda}{\Lambda} + \Lambda\delta\mu^2+\delta\Lambda\delta\mu^2 )\\
    D_{\mathrm{KL}}(p\|\hat{p}) &\approx \frac{1}{2}\Lambda(\delta\mu)^2 + \frac{1}{4\Lambda^2}(\delta\Lambda)^2 \\
    &\approx D_{\mu} + D_{\Lambda}
\end{align*}
We get the final expression by removing the third-order terms ($O(\delta\Lambda^3)$ \& $\delta\Lambda\delta\mu^2$) for a second-order approximation.

Although this proves separability, in practice there is one final step.
While a sending node could encode $\Lambda$ and send $\hat{\Lambda}$, quantisation errors can cause $\hat{\Lambda}$ to be reconstructed negative, causing an ill-posed graph and \ac{GBP} to diverge.
To guarantee positivity, we instead encode and send $H=\log{\Lambda}$. 
As such, we can say:
\begin{align*}
    \delta H &= \hat{H}-H \\
    &= \log({\Lambda+}\delta\Lambda) - \log{\Lambda} \\
    &= \log({1+\frac{\delta\Lambda}{\Lambda}}) \\
    &= \frac{\delta\Lambda}{\Lambda} - \frac{1}{2}(\frac{\delta\Lambda}{\Lambda})^2 + O(\delta\Lambda)^3
\end{align*}
Where we have used the expansion $\log(1+x)=x-\frac{x^2}{2}+O(x^3)$.
To first-order then, $\delta H \approx \frac{\delta\Lambda}{\Lambda}$, or $\delta\Lambda\approx\Lambda\delta H$.
That means
\begin{align*}
    D_{\Lambda} &= \frac{1}{4\Lambda^2}(\delta\Lambda)^2 \\
    &\approx \frac{1}{4} \delta H^2
\end{align*}

Although we have used a first-order approximation for $\delta H$, because this term is squared in $D_{\Lambda}$ our expression for $D_{\mathrm{KL}}(p||\hat{p})$ remains correct to second-order.

\newpage
\subsection{Proof that the KL Divergence Between a Multivariate Gaussian and its Quantised Distribution Is Separable to Second Order}
\label{app:vector-fisher}

This proof proceeds in 3 parts, each divided into their own Sections. 
Firstly, we prove that the \ac{KL} divergence between a multivariate Gaussian and its Quantised Parameters $D_{\mathrm{KL}}$ can be separated into contributions from its $\bm{\mu}$ values and its $\bm{\Lambda}$ values, $D_{\bm{\mu}}$ \& $D_{\bm{\Lambda}}$.
We then show how to calculate the $D_{\bm{\mu}}$ contribution from each individual value in the $\bm{\mu}$ vector, and lastly we show how to separate the $D_{\bm{\Lambda}}$ contribution of each value in the $\bm{\Lambda}$ matrix.

The sole assumption required for this proof is that the quantisation error of each parameter is small, such that we can approximate $D_{KL}$ to second-order.

\subsubsection{Separating KL Divergence into Mean and Precision Contributions}
The \ac{KL} Divergence between two multivariate Gaussian distributions: $p(\bm{x}) = \mathcal{N}(\bm{\mu}, \bm{\Lambda}^{-1})$, $q(\bm{x})=\mathcal{N}(\hat{\bm{\mu}}, \bm{\hat{\Lambda}}^{-1})$ is given by:
\begin{equation}  
\label{eqn:KL_vector_gaussians}
    D_{\mathrm{KL}}(p\|q) = \frac{1}{2}[\operatorname{tr}(\bm{\hat{\Lambda}}\bm{\Lambda}^{-1}) + (\bm{\hat{\mu}}-\bm{\mu})^T \bm{\hat{\Lambda}}(\bm{\hat{\mu}}-\bm{\mu})-d-\ln{\det{(\bm{\hat{\Lambda}}\bm{\Lambda}^{-1})}}]
\end{equation}
where $d$ is the dimension of the multivariate Gaussians.

Let $q(\bm{x})$ be the quantised counterpart of $p(\bm{x})$,$\hat{p}(\bm{x})$, such that $\bm{\hat{\mu}}=\bm{\mu} + \delta\bm{\mu}$ \& $\bm{\hat{\Lambda}}=\bm{\Lambda}+\delta\bm{\Lambda}$.
Then eqn \ref{eqn:KL_vector_gaussians} becomes:
\begin{align*}
\label{eqn:kl_quantised_gaussians}
    D_{\mathrm{KL}}(p\|\hat{p}) = &\frac{1}{2}[
    \operatorname{tr}((\bm{\Lambda}+\delta\bm{\Lambda})\bm{\Lambda}^{-1}) 
    + \delta\bm{\mu}^T (\bm{\Lambda}+\delta\bm{\Lambda})\delta\bm{\mu} \\
    &- d
    - \ln{\det{((\bm{{\Lambda}}+\delta\bm{\Lambda})\bm{\Lambda}^{-1})}}]
\end{align*}

Which contains 3 key terms:
\begin{align*}
 & \text{trace:} & \operatorname{tr}((\bm{\Lambda}+\delta\bm{\Lambda})\bm{\Lambda}^{-1}) & = \operatorname{tr}(\bm{I}+\delta\bm{\Lambda}\bm{\Lambda}^{-1}) \\
 & & &= d + \operatorname{tr(\delta\bm{\Lambda}}\bm{\Lambda}^{-1}) \\
 & \text{mahalonobis:} & \delta\bm{\mu}^T (\bm{\Lambda}+\delta\bm{\Lambda})\delta\bm{\mu} & = \delta\bm{\mu}^T \bm{\Lambda}\delta\bm{\mu} \\
 & & &\quad+\delta\bm{\mu}\delta\bm{\Lambda}\delta\bm{\mu} \\
 & \text{log-determinant:} & \ln{\det{((\bm{{\Lambda}}+\delta\bm{\Lambda})\bm{\Lambda}^{-1})}} & = \ln{\det{(\bm{I}+\delta\bm{\Lambda}\bm{\Lambda}^{-1})}}
\end{align*}

If we assume our quantisation noise is small such that the third-order expression $\delta\bm{\mu}\delta\bm{\Lambda}\delta\bm{\mu}$ is negligible, and make use of the second-order approximation $\ln\det(\bm{I}+\bm{X}) \approx \operatorname{tr}(\delta\bm{\Lambda}\bm{\Lambda}^{-1})-\frac{1}{2}\operatorname{tr}((\delta\bm{\Lambda}\bm{\Lambda}^{-1})^2)$, when we substitute these terms back we get:
\begin{align*}
    D_{\mathrm{KL}}(p\|\hat{p}) &\approx \frac{1}{2}[ d
    + \operatorname{tr(\delta\bm{\Lambda}}\bm{\Lambda}^{-1})
    + \delta\bm{\mu}^T \bm{\Lambda}\delta\bm{\mu} \\
    &\quad - d
    - \operatorname{tr(\delta\bm{\Lambda}}\bm{\Lambda}^{-1})
    + \frac{1}{2}\operatorname{tr}(\delta\bm{\Lambda}\bm{\Lambda}^{-1})^2] \\
    & \approx \frac{1}{2}\delta\bm{\mu}^T \bm{\Lambda}\delta\bm{\mu} + \frac{1}{4}\operatorname{tr}(\delta\bm{\Lambda}\bm{\Lambda}^{-1})^2 \\
    &\approx D_{\bm{\mu}} + D_{\bm{\Lambda}}
\end{align*}

\subsubsection{Separating KL Divergence's Mean Contribution into Contributions from Scalar Mean Values}

Next we show that we can decompose the $D_{\mathrm{KL}}$ contribution from the $\bm{\mu}$ vector, $D_{\bm{\mu}}$, into contributions of scalar values.

We can use Cholesky decomposition to write $\bm{\Lambda}=\bm{L}\bm{L}^T$, where $\bm{L}$ is $\bm{\Lambda}$'s Cholesky factor, because $\bm{\Lambda}$ is a symmetric, positive-definite matrix.
Note that $\bm{L}$ is a lower-triangular matrix.

Consider the transformation 
\begin{equation}
\label{eqn:append_z_transform}    
    \bm{z}= \bm{L}^T \bm{\mu}
\end{equation}
which is equivalent to whitening $\mu$'s co-ordinates to remove any correlations.
That means $\delta\bm{z}=\bm{z}-\hat{\bm{z}} = \bm{L}^T\bm{\mu}-\bm{L}^T\hat{\bm{\mu}}=\bm{L}^T(\bm{\mu}-\hat{\bm{\mu}})=\bm{L}^T\delta\bm{\mu}$.

We can then write:
\begin{align*}
    D_{\bm{\mu}} &= \frac{1}{2}\delta\bm{\mu}^T\bm{\Lambda}\delta\bm{\mu} \\
     &= \frac{1}{2}\delta\bm{\mu}^T\bm{L}\bm{L}^T\delta\bm{\mu} \\
     &= \frac{1}{2}(\bm{L}^T\delta\bm{\mu})^2 \\
     &= \frac{1}{2}\delta\bm{z}^T\delta\bm{z} \\
     &= \sum_{i=1}^m\frac{1}{2}\delta z_i^{2}
 \end{align*}
 where $\delta z_{i}$ is the $i$-th element of $\delta\bm{z}=\bm{L}^T\delta\bm{\mu}$ and $m$ is the dimension of vectors $\bm{\mu}$ \& $\bm{z}$.

\subsubsection{Separating KL Divergence's Precision Contribution into Contributions from Scalar Precision Values}

Lastly we show that we can decompose the $D_{\mathrm{KL}}$ contribution from the $\bm{\Lambda}$ matrix, $D_{\bm{\Lambda}}$, into contributions of scalar values.

We defined $D_{\bm{\Lambda}}$ as 
\begin{equation}
\label{eqn:append_d_lambda}
    D_{\bm{\Lambda}} = \frac{1}{4}\operatorname{tr}(\delta\bm{\Lambda}\bm{\Lambda}^{-1})^2
\end{equation}

If we then use equation \ref{eqn:append_z_transform}'s transform on $\bm{\Lambda}$ as we did for $\bm{\mu}$, we define
\begin{align*}
    \bm{S} &= \bm{L}^{-1} \bm{\Lambda} \bm{L}^{-T} =\bm{I} \\
    \hat{\bm{S}} &= \bm{L}^{-1} \hat{\bm{\Lambda}} \bm{L}^{-T} \\
    \delta\bm{S} & = \hat{\bm{S}} - \bm{S} \\
    &= \bm{L}^{-1} \hat{\bm{\Lambda}} \bm{L}^{-T} - \bm{L}^{-1} \bm{\Lambda} \bm{L}^{-T} \\
    &= \bm{L}^{-1} (\hat{\bm{\Lambda}}-\bm{\Lambda}) \bm{L}^{-T}\\
    &= \bm{L}^{-1}\delta\bm{\Lambda}\bm{L}^{-T}
\end{align*}

Note that $\delta\bm{S}$ is symmetric because $\delta\bm{\Lambda}$ is symmetric.
For a symmetric matrix $\delta\bm{S}$, $\operatorname{tr}(\delta\bm{S}^2) = \operatorname{tr}(\delta\bm{S}^T\delta\bm{S}) = \|\delta\bm{S}\|_F^2$, where $\|\delta\bm{S}\|_F^2$ is the Frobenius norm of $\delta\bm{S}$ (defined as $\|\delta\bm{S}\|_F^2=\sum^m_{i=1}\sum^m_{j=1}|\delta s_{ij}|^2$ for an $m$x$m$-dimensional matrix).

Combining these expressions we see:
\begin{align*}
    \|\delta\bm{S}\|^2_F &= \operatorname{tr}(\delta\bm{S}^2) \\
    &= \operatorname{tr}(\bm{L}^{-1}\delta\bm{\Lambda}\bm{L}^{-T}\bm{L}^{-1}\delta\bm{\Lambda}\bm{L}^{-T}) \\
    &= \operatorname{tr}(\bm{L}^{-1}\delta\bm{\Lambda}(\bm{L}\bm{L}^T)^{-1}\delta\bm{\Lambda}\bm{L}^{-T}) \\
    &= \operatorname{tr}(\bm{L}^{-1}\delta\bm{\Lambda}\bm{\Lambda}^{-1}\delta\bm{\Lambda}\bm{L}^{-T}) \\
    &= \operatorname{tr}(\delta\bm{\Lambda}\bm{\Lambda}^{-1}\delta\bm{\Lambda}\bm{L}^{-T}\bm{L}^{-1}) \\
    &= \operatorname{tr}(\delta\bm{\Lambda}\bm{\Lambda}^{-1}\delta\bm{\Lambda}(\bm{L}\bm{L}^T)^{-1}) \\
    &= \operatorname{tr}(\delta\bm{\Lambda}\bm{\Lambda}^{-1}\delta\bm{\Lambda}\bm{\Lambda}^{-1}) \\
    &= \operatorname{tr}((\delta \bm{\Lambda} \bm{\Lambda}^{-1})^2)
\end{align*}
where we have used the trace operator's cyclic invariance property ($\operatorname{tr}(\bm{A}\bm{B}\bm{C}) = \operatorname{tr}(\bm{B}\bm{C}\bm{A}) = \operatorname{tr}(\bm{C}\bm{A}\bm{B}) \neq \operatorname{tr}(\bm{A}\bm{C}\bm{B})$). 

We can therefore say
\begin{align}
    \label{eqn:d_lambda}
    D_{\bm{\Lambda}} &= \frac{1}{4}\| \bm{L}^{-1} \delta\bm{\Lambda} \bm{L}^{-T} \|^2_F \\
     &= \frac{1}{4} \| \delta \bm{S} \|_F^2 \\
     &= \frac{1}{4}\sum_{i=1}^m \sum_{j=1}^m\delta S_{ij}^2
\end{align}

Although this proves separability, in practice there is one final step.
While a sending node could map $\bm{\Lambda}$ to $\bm{S}$ then encode and send $\hat{\bm{S}}$, the quantisation errors in $\hat{\bm{S}}$ can cause $\hat{\bm{\Lambda}}$ to be reconstructed non-positive definite, making the graph ill-posed and causing \ac{GBP} to diverge.

To guarantee positive-definiteness, we instead encode and send $\bm{H}=\log{\bm{S}}$.
If we expand $\bm{H}$ around $\bm{S}=\bm{I}$ (or $\delta\bm{S}=0)$ we see
\begin{align*}
    \bm{H} &= \log{\bm{S}} \\
    &= (\bm{S}-\bm{I}) - \frac{1}{2}(\bm{S}-\bm{I})^2+\frac{1}{3}(\bm{S}-\bm{I})^3+\dots \\
    &\approx (\bm{S} - \bm{I}) \\
    &\approx \delta\bm{S}
\end{align*}
where we have assumed $\delta\bm{S}$ is small to use the first-order approximation of $\bm{H}$.
This means
\begin{equation}
    D_{\bm{\Lambda}} \approx \frac{1}{4} \| \bm{H} \|^2_F = \frac{1}{4}\sum_i^m\sum_j^m h_{ij}^2
\end{equation}

Note that while we have taken a first-order approximation of $\bm{H}$, this term is squared in $D_{\bm{\Lambda}}$, keeping our expression for $D_{\bm{\Lambda}}$ and $D_{\mathrm{KL}}$ correct to second-order.

\newpage
\subsection{Comparison of Predictive Distributions}
\label{sec:app_predictions}
\begin{figure*}[t]
\centering
\includegraphics[width=0.9\textwidth]{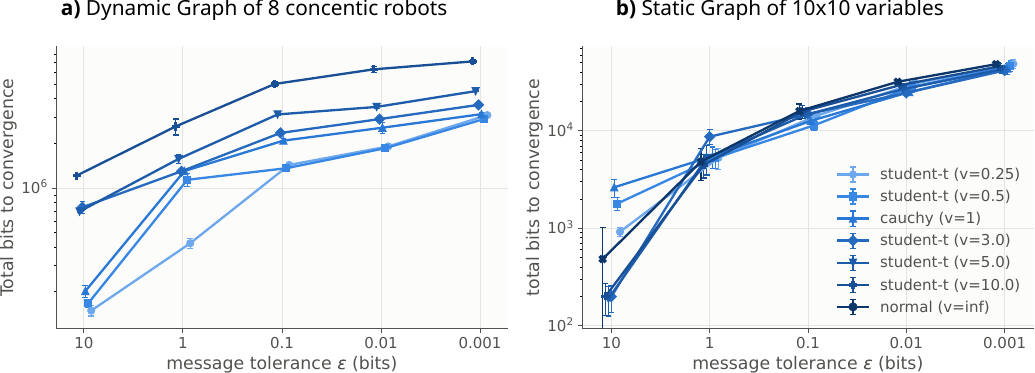}
\caption{\textbf{Heavier tails cause less communication in dynamic graphs, but offer minimal change in static graphs.}
We vary a predictive student-t distribution's degrees of freedom $v$ across 2 graph topologies to test the influence of tail mass on communication, where large $v$ creates light tails.
In dynamic graphs lowering $v$ results in fewer bits transmitted, while tail mass has a smaller impact at small $\epsilon$ in static graphs.
This is because in dynamic graphs, edges have short lifespans during which messages can change significantly.
light-tailed distributions require many bits for large changes, but heavy-tailed distributions converge to the correct predictive interval quickly.
We use a Cauchy distribution ($v=1$) in Section \ref{sec:experiments} because of its well-optimised inverse \ac{CDF} implementation.
}
\label{fig:predictive_distribution_tails}
\end{figure*}

We investigate how the choice of predictive distribution affects the communication-accuracy trade-off of our quantisation scheme. 
Two properties guide this choice.
First, the inverse \ac{CDF} should be computationally cheap.
Our implementation of Section \ref{sec:scalar_encoding_scheme}'s predictive distributions recursively divides the $[0.0, 1.0)$ interval, mapping the midpoint of the resulting interval through the prediction's inverse \ac{CDF} for its corresponding parameter value.
Since this operation is repeated for every bit allocated, its computational cost significantly affects encoding time.
Second, we expect successive messages parameters to be similar, with changes equally likely to be higher or lower.
We therefore consider symmetric, unimodal distributions  centred on the previous parameter value.

To investigate the effect of tail heaviness, we vary the degrees of freedom $\nu$ in a student-t distribution from a Gaussian ($\nu=\infty$) through Cauchy ($\nu$=1.0) to heavier tailed distributions ($\nu<1$).
We measure the total bits transmitted to convergence at different values of $\epsilon$ in 2 synthetic settings - a "static" $10\times10$ scalar grid graph and a "dynamic" multi-robot localisation problem involving 8 robots moving in concentric circles, observing each other and 3 landmarks.
Results are shown in Figure \ref{fig:predictive_distribution_tails}.

In static graphs, distribution choice has relatively little impact at small $\epsilon$, whereas in dynamic graphs, heavier-tailed distributions substantially reduce communication.
We attribute this difference to edge lifespan.
In dynamic graphs, edges are created and destroyed in a short number of iterations, during which messages can change significantly before stabilising.
Heavy-tailed distribution assign greater probability to large deviations, requiring fewer bits to encode these changes.
Although $\nu=0.25$ or $\nu=0.5$ can further reduce communication, we selectthe Cauchy distribution ($v=1$) because of its cheaper, closed-form inverse \ac{CDF}.

We also compare a fixed scale $\sigma=1$ against an adaptive scale $\sigma_t=|z_{t-1}-z_{t-2}|$, based successive parameter changes. 
Given $z$ is whitened by $L_{t-1}$, $\sigma=1$ corresponds to scaling the prediction according to the previous message's covariance.
$\sigma=1$ reduces transmitted bits by 11\% at comparable $ATE_t$, so we adopt a Cauchy distribution with unit scale throughout.

Importantly, any continuous predictive distribution with infinite support can represent any arbitrary parameter value to arbitrary precision.
The choice of distribution therefore only affects encoding efficiency.
As a result, we use the same prediction across all experiments rather than optimising it for individual settings.

\newpage
\subsection{Comparison of Bit Allocation Techniques}
\label{sec:app_allocation}
\begin{table}
\centering
\caption{\textbf{Our allocation method achieves a communication reduction of $4.6\times$ while increasing encoding time by $1.45\times$ relative to round-robin.} 
We compare several bit allocation methods' communication, encode time and convergence on a 2D $10\times10$ linear grid graph.
While the graph converged under all techniques, ours achieved the joint fewest bits for a modest encoding time per message.}
\label{tab:allocation}
\begin{tabular}{lrrrrr}
\toprule
Allocation & bits to converge & iterations & final energy & bits/msg & encode ($\mu$s) \\
\midrule
Ours (scalar search) & 50,084 $\pm$ 3,887 & 14.0 $\pm$ 1.2 & 7.5e-03 $\pm$ 8.7e-04 & 5.80 $\pm$ 0.73 & 711 $\pm$ 38  \\
Exhaustive & 50,084 $\pm$ 3,887 & 14.0 $\pm$ 1.2 & 7.5e-03 $\pm$ 8.7e-04 & 5.80 $\pm$ 0.73 & 22,450 $\pm$ 462 \\
Water-filling & 66,719 $\pm$ 5,992 & 13.0 $\pm$ 1.2 & 3.1e-03 $\pm$ 6.1e-04 & 8.42 $\pm$ 0.65 & 690 $\pm$ 73 \\
Greedy & 98,113 $\pm$ 6,102 & 14.4 $\pm$ 1.7 & 6.6e-03 $\pm$ 3.0e-03 & 11.06 $\pm$ 1.63 & 526 $\pm$ 26 \\
Round-robin & 229,647 $\pm$ 30,208 & 21.4 $\pm$ 4.7 & 9.1e-03 $\pm$ 7.8e-04 & 16.65 $\pm$ 2.63 & 490 $\pm$ 37 \\
\bottomrule
\end{tabular}
\end{table}

When quantising a message's parameters, many possible bit allocations may satisfy the constraint $D_{KL}\le \epsilon$.
Our objective is to find the optimal allocation minimising bits transmitted. 
However more computation is required for more exact searches, introducing a trade-off between communication efficiency and encoding time. 
We therefore compare five approaches for allocating bits:

\begin{enumerate}
    \item \textbf{Exhaustive search:} Evaluates all joint combinations of per-parameter bit allocations to find the minimum total bit count satisfying $\epsilon$. 
    This is optimal but scales combinatorially with the number of parameters.
    \item \textbf{Greedy:} Iteratively allocates the next bit to the parameter that results in the next greatest reduction in $D_{KL}$. 
    This is computationally cheap but $D_{KL}$ is not guaranteed to monotonically decrease with additional bits, so greedy allocation can overlook improvements requiring multiple additional bits, resulting in suboptimal allocations.
    While keeping a running minimum of $D_{KL}$ per bit can help, it's still suboptimal.
    \item \textbf{Round-robin:} Naively allocates bits to each parameter in turn until the whole message satisfies $\epsilon$.
    \item \textbf{Water-filling:} Models and estimates the $D_{KL}$ contribution of each parameter with additional bits rather than explicitly calculating each candidate allocation (as ours does).
    It then uses a closed-form solution for reverse water-filling to determine allocation (see \citet{cover&thomas}).
    \item \textbf{Ours (scalar search):} Explicitly calculates the $D_{KL}$ contribution of each parameter individually with additional bits, then searches these precomputed values for the minimum-bit allocation satisfying $\epsilon$.
\end{enumerate}

To evaluate these approaches, we used a $10\times10$ grid of 2D variables with linear (Gaussian) factors. 
Results are shown in Table \ref{tab:allocation}.

Our method matches exhaustive search in total bits, iterations and final energy, while significantly reducing encoding time. 
Unsurprisingly, round-robin resulted in higher communication costs and large bits/msg, but it required the least encoding time.
Water-filling and greedy allocation offer slightly lower encoding times than ours ($2\%$ \& 26$\%$ respectively), but require $33\%$ and $96\%$ more total bits. 

Our method was therefore chosen as the best balance of communication efficiency and computational cost.
For higher-dimensional messages, where our bit allocation optimisation may become prohibitively prohibitive, approximate methods such as water-filling could offer a useful alternative.

\newpage
\subsection{Multi-Robot Localisation Using MR.CLAM}
\label{sec:app_mrclam}
We evaluate our method on the 9 MR.CLAM multi-robot localisation datasets \citep{mr_clam}, comprised of 2D measurements between 5 robots and up to 20 landmarks.
For each dataset we select 3 landmarks at random and retain all inter-robot measurements.
Dense measurements are downsampled to keyframes at one-second intervals, outliers are removed, and factor graphs are built using estimated measurement noise.
GTSAM, \ac{GBP} and ours all use the same factor graph and measurements.

\begin{figure*}
\centering
\includegraphics[width=0.8\textwidth]{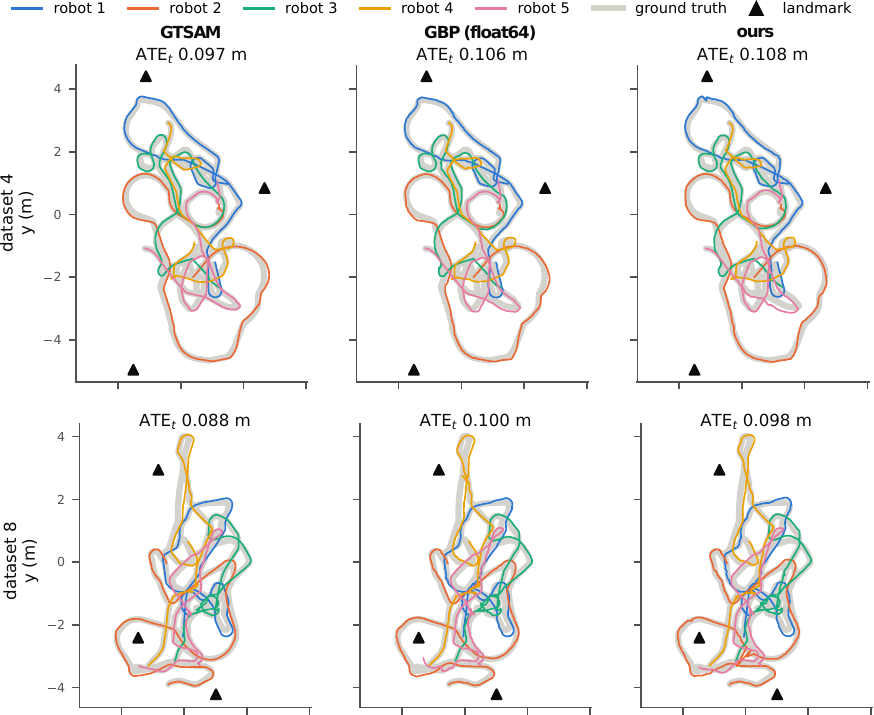}
\caption{\textbf{Representative trajectories from MR.CLAM multi-robot localisation dataset.}
We use measurements from 3 randomly initialised landmarks in each dataset, and use measurements from all 5 robots.
We see that trajectory error is comparable between GTSAM, \ac{GBP} and ours.
}
\label{fig:mr_clam}
\end{figure*}

Our method achieves comparable mean $ATE_t$ to standard \ac{GBP} ($0.138$m versus $0.140$m), while reducing total transmitted bits by $98\%$ and inter-robot communication by $96.5\%$.
Although $ATE_t$ varies considerably between datasets, the same variation is also observed in standard \ac{GBP} and GTSAM, implying that quantisation introduces little additional error. 
Representative trajectories are shown in Fig. \ref{fig:mr_clam}, with aggregated results in Table \ref{tab:mr_clam}.

\begin{table}[t]
\centering
\caption{\textbf{Ours achieves comparable $ATE_t$ to \ac{GBP} using 3.5\% of the communication between robots across MR.CLAM's multi-robot localisation datasets.}
Results are shown as mean $\pm$ std. across all 9 datasets.
Note that "Inter-Robot bits" identifies communication between robots, rather than messages passed in robots' internal factor graphs.
}
\label{tab:mr_clam}
\begin{tabular}{lcrrr}
\toprule
Method & Centralised & ATE$_t$ (m) & Total bits & Inter-Robot bits \\
\midrule
GTSAM & y & 0.111 $\pm$ 0.044 & N/A & N/A \\
GBP (float64) & n & 0.140 $\pm$ 0.073 & 510,955,904 $\pm$ 30,349,175 & 57,995,648 $\pm$ 5,671,135 \\
ours & n & 0.138 $\pm$ 0.082 & 11,348,958 $\pm$ 1,723,646 & 2,032,302 $\pm$ 271,759 \\
\bottomrule
\end{tabular}
\end{table}

\newpage
\begin{figure*}
\centering
\includegraphics[width=0.9\textwidth]{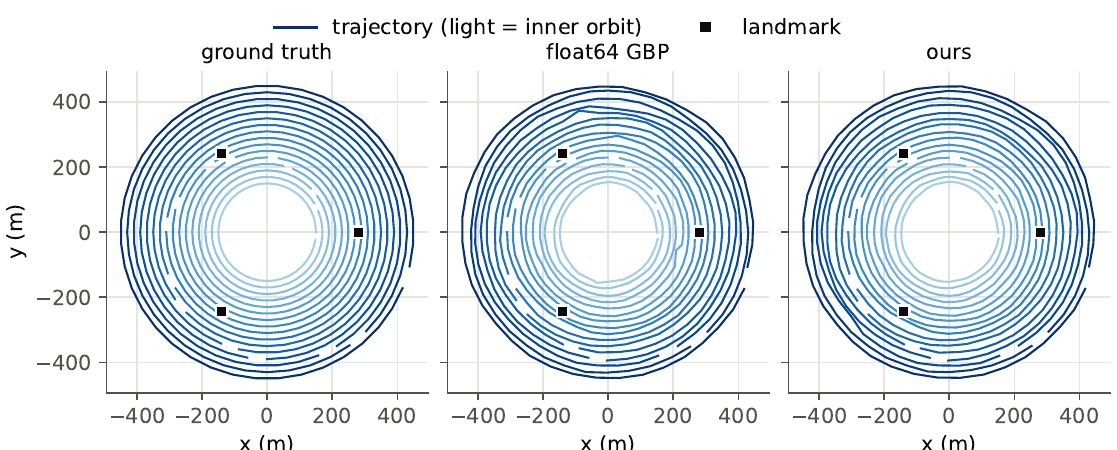}
\caption{\textbf{Multi-Robot Localisation Trajectories from Table \ref{tab:ablations}'s Experiment.}
We compare the trajectories of 16 robots moving in concentric circles, using measurements of each other and 3 landmarks to localise. 
The ablations of Table \ref{tab:ablations} compare many quantisation techniques in the same setting across multiple seeds, but the trajectories shown are for a single seed of standard float64 \ac{GBP} and ours (which uses both whitening and optimised bit allocation).
Both standard float64 \ac{GBP} and ours achieve similar trajectories - any relative improvements by ours is interpreted as stemming from random fluctuations between seeds.
}
\label{fig:multi_robot_trajectories}
\end{figure*}

\newpage
\subsection{Implementation Details}
\label{sec:app_params}
\noindent \textbf{Hardware} \\
All experiments are run locally with the hardware specifications below. \\
CPU = Intel Core Ultra 5 245KF 14 Core LGA1851 Processor \\
RAM = Corsair Vengeance DDR5 32GB (2x16GB) 5600Mhz \\
Memory = 2x WD Black SN850X 2TB NVMe PCIe 4.0 Solid State Drive \\

\noindent \textbf{Tuneable parameters} \\
There were several parameters used throughout the experiments included in this work. 
Their values are detailed below. \\

\noindent \underline{Parameters used for pose graph optimisation (Fig \ref{fig:pose_graphs})} \\
\ac{GBP} iterations = 1000 \\
message tolerance = $10^{-7}$ bits \\ 
max bits per parameter = 32 \\
relinearisation tolerance = 0.0 (every iteration) \\
message damping = 0.2 \\

\noindent \underline{Parameters used in ablations (Table \ref{tab:ablations})} \\
number of landmarks = 3 \\
number of robots = 16 \\
min circle radius = 150 \\
max circle radius = 450 \\
communication range = 300 \\
number of poses per circle = 40 \\
\ac{GBP} iterations per pose = 3 \\
active window size = 6 poses \\
message tolerance = 0.01 bits \\
relinearisation tolerance = 0.01 \\
max bits per parameter = 32 \\
message damping = 0.2 \\

\noindent \underline{Parameters used to validate local message error (Figs \ref{fig:assumptions_test}a \& \ref{fig:assumptions_test}b)} \\
\noindent \textit{Ring Graph}: \\
number of variables = 100 \\
number of priors = 17 \\
max bits per parameter = 64 \\
factors = linear, Euclidean, 2D \\
message damping = 0.0 \\

\noindent \textit{Grid Graph}: \\
number of variables = 100 \\
number of priors = 17 \\
max bits per parameter = 64 \\
factors = linear, Euclidean, 2D \\
message damping = 0.0 \\

\noindent \textit{Robot Web Graph}: \\
number of landmarks = 3 \\
number of robots = 5 \\
min circle radius = 260 \\
max circle radius = 340 \\
communication range = 300 \\
number of poses per circle = 20 \\
\ac{GBP} iterations per pose = 10 \\
active window size = 6 poses \\
relinearisation tolerance = 0.01 \\
max bits per parameter = 64 \\
message damping = 0.8 \\

\noindent \underline{Parameters used to compare $D_{KL}$ and its approximation (Fig \ref{fig:assumptions_test}c)} \\
number of variables = 100 \\
number of priors = 17 \\
max bits per parameter = 32 \\
factors = linear, Euclidean, Scalar (1D) \\
message damping = 0.0 \\

\noindent \underline{Parameters used to compare whitening by $L_{t-1}$ instead of $L_t$ (Fig \ref{fig:assumptions_test}d}) \\
trials per $r$ value = 200 \\
previous-mean spread, $\sigma$ = 100 per co-ordinate \\
message tolerance = 0.01 bits \\

\noindent \underline{Parameters used to compare predictive distributions (Fig \ref{fig:predictive_distribution_tails})} \\
\noindent \textit{Dynamic Graph}: \\
number of landmarks = 3 \\
number of robots = 8 \\
min circle radius = 230 \\
max circle radius = 370 \\
communication range = 300 \\
number of poses per circle = 39 \\
\ac{GBP} iterations per pose = 3 \\
active window size = 6 poses \\
message tolerance = 0.01 bits \\
relinearisation tolerance = 0.01 \\
max bits per parameter = 32 \\
message damping = 0.0 (every iteration) \\

\noindent \textit{Static Graph}: \\
number of variables = 100 \\
number of priors = 17 \\
max bits per parameter = 32 \\
factors = linear, Euclidean, scalar (1D) \\
message damping = 0.2 \\

\noindent \underline{Parameters used to compare allocation techniques (Table \ref{tab:allocation})} \\
number of variables = 100 \\
number of priors = 17 \\
message tolerance = 0.01 bits \\
max bits per parameter = 32 \\
factors = linear, Euclidean, 2D \\
message damping = 0.0 \\

\noindent \underline{Parameters used in MR.CLAM experiments (Table \ref{tab:mr_clam} \& Fig. \ref{fig:mr_clam})} \\
keyframe intervals = 1 second \\
GBP iterations per keyframe = 5 \\
active window = 20 keyframes \\
relinearisation tolerance = 0.01 \\
message tolerance = 0.003 bits \\
max bits per parameter = 32 \\
factors = non-linear, SE2 \\
message damping = 0.2 \\

\end{document}